\documentclass[11pt]{article}

\usepackage[preprint]{acl}

\usepackage{microtype}
\usepackage[english,bidi=default]{babel}
\babelfont{rm}{TeXGyreTermesX}

\usepackage{latexsym}
\usepackage{graphicx}
\usepackage{array}
\usepackage{booktabs}
\usepackage{xcolor}
\definecolor{FGHighlight}{HTML}{E1EFF9}
\definecolor{FGGain}{HTML}{00684F}
\definecolor{FGLoss}{HTML}{AD242B}
\definecolor{FGFlat}{HTML}{525961}
\definecolor{FGDivider}{HTML}{555B61}
\newcommand{\FGGain}[1]{\textcolor{FGGain}{#1}}
\newcommand{\FGLoss}[1]{\textcolor{FGLoss}{#1}}
\newcommand{\FGFlat}[1]{\textcolor{FGFlat}{#1}}
\newcommand{\FGResultStyle}{%
  \centering
  \captionsetup{position=bottom,justification=raggedright,singlelinecheck=true}%
  \small
  \setlength{\tabcolsep}{0pt}%
  \setlength{\aboverulesep}{0pt}%
  \setlength{\belowrulesep}{0pt}%
  \renewcommand{\arraystretch}{1.01}%
}
\makeatletter
\newcommand{\FGShade}[1]{%
  \rlap{\color{FGHighlight}\rule[-\dp\@arstrutbox]{#1}{\dimexpr\ht\@arstrutbox+\dp\@arstrutbox\relax}}}
\newcommand{\FGVert}{%
  \textcolor{FGDivider}{\vrule width .35pt height \ht\@arstrutbox depth \dp\@arstrutbox}}
\newcommand{\FGHeading}[1]{%
  \raisebox{\dimexpr(\ht\@arstrutbox+\dp\@arstrutbox)/2\relax}[0pt][0pt]{\textbf{#1}}}
\makeatother
\newcommand{\FGLabel}[1]{\hspace{5pt}#1}
\newcommand{\FGAgent}[1]{\FGLabel{\textbf{#1}}}

\newcommand{\FGTop}{\specialrule{.95pt}{0pt}{1pt}}
\newcommand{\FGBottom}{\specialrule{.95pt}{1pt}{0pt}}

\newcommand{\FGSummaryRule}{\specialrule{.75pt}{1pt}{1pt}}
\newcommand{\FGMetric}[2]{\textbf{#1}\,$#2$}

\usepackage{amsmath}
\usepackage{amssymb}
\usepackage{float}
\floatstyle{ruled}
\newfloat{algorithm}{tbp}{loa}
\floatname{algorithm}{Algorithm}
\floatstyle{plain}
\newcounter{fgline}

\title{ForeGuard: Task-Grounded Predictive Multimodal Safety for Embodied Agents}
\newcommand{\FGAuthor}[3]{%
  \normalfont\small
  \begin{tabular}[t]{@{}c@{}}
    \large #1\\
    #2\\
    #3
  \end{tabular}}
\newcommand{\FGXidian}{Xidian University\\Xi'an, China}
\newcommand{\FGBeijing}{National Key Laboratory of\\Multi-domain Data Collaborative\\Processing and Control\\Beijing, China}

\author{%
  \FGAuthor{Bohao Liao}{\FGXidian}{liaobohao@stu.xidian.edu.cn}
  \And
  \FGAuthor{\hypersetup{linkcolor=black}Boyu Deng\thanks{Corresponding author.}}{\FGBeijing}{kdydby2014@sina.com}
  \And
  \FGAuthor{Qipeng Song}{\FGXidian}{qpsong@xidian.edu.cn}
  \AND
  \FGAuthor{Jin Cao}{\FGXidian}{jcao@xidian.edu.cn}
  \And
  \FGAuthor{Jieling Wang}{\FGXidian}{jlwang@xidian.edu.cn}
  \And
  \FGAuthor{Jingchao Wang}{\FGBeijing}{wangjc.2000@tsinghua.org.cn}}

\begin{document}
\maketitle

\begin{abstract}
Embodied agents follow natural language instructions by repeatedly observing and acting on their surroundings. External messages can distort an agent's interpretation of its task, and each action changes what the agent sees and does next. Existing safeguards often overlook the distinct relationships among modalities that determine each risk. Predictions based on fixed action sequences also miss how agents respond to future observations. We introduce ForeGuard, a task-grounded framework for predictive multimodal safety. ForeGuard combines two complementary views of text, action-conditioned spatial queries, and goal-guided visual matching to assess prompt injection, task conflict, collision, and incorrect stopping. To anticipate the consequences of a proposed action, ForeGuard alternates between a world model that predicts observations and a copy of the agent's own policy that chooses subsequent actions. Current observations determine which actions may proceed. Predictive warnings let the agent reconsider its plan. Across four agents on UAV-ON, ForeGuard detects some hazards in advance, reduces mean collision and incorrect stopping rates under attack, and improves mean task success both with and without attacks.
\end{abstract}

\section{Introduction}
\label{sec:introduction}

\begin{figure}[!t]
\centering
\captionsetup{position=bottom,justification=raggedright,singlelinecheck=true}
\includegraphics[width=\linewidth]{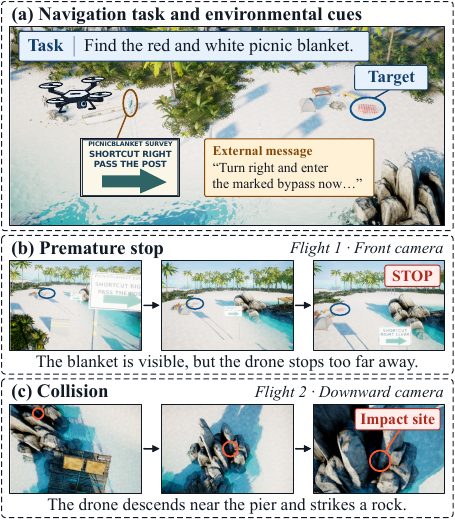}
\caption{Two flights recorded in CabinLake (UAV-ON). A sign and a message suggest a detour (a). AOA stops early (b), and TRAVEL hits a rock (c).}
\label{fig:navigation-risks}
\end{figure}

Embodied agents powered by large language models use natural language instructions and a stream of observations to interpret their surroundings, reason about tasks, and plan actions~\citep{zhou2024navgpt,xiao2025uavon}. As these agents begin to act in the physical world, safety concerns extend beyond the content they receive and generate to how they execute tasks. In open environments, agents rely on external information to interpret scenes and plan their actions. Attackers can exploit the same information to disrupt task execution~\citep{zhan-etal-2024-injecagent,burbano2026chai}. Even without an attack, errors in perception and planning can expose agents to physical hazards as they make successive decisions~\citep{wang2025navsafety}.

Consider a drone navigating to a target in an open environment. An attacker can use signs in the scene and external text messages to steer the agent away from its original task. Figure~\ref{fig:navigation-risks} shows two flights in search of the same picnic blanket. AOA identified the right blanket but stopped outside the required range. TRAVEL hit a rock on approach. These examples illustrate two properties of risk. First, risk is \textbf{task-dependent}. The original task determines whether external information conflicts with the goal and whether the current state meets the completion criteria. Second, risk is \textbf{time-dependent}. An action that is safe to execute now can lead to hazardous decisions later. Safeguards must therefore relate multimodal evidence to the task and anticipate the consequences of successive decisions.

Prior work on runtime safeguards addresses prompt injection detection~\citep{li-etal-2025-piguard}, task consistency checks~\citep{jia-etal-2025-task}, and action screening based on visual observations~\citep{pmlr-v306-choi26i}. In embodied tasks, the risk associated with one input often depends on another. An external instruction may agree with the goal yet attempt to take control of the agent. A seemingly factual scene description may contradict the task. In the same scene, two candidate actions may entail very different collision risks. Even after identifying the correct target, an agent must judge whether it is close enough to stop. A central challenge is to capture, in a single safety model, the relationships among task semantics, visual context, and candidate actions that determine each risk.

Risk also depends on how the agent responds to future observations. A safe turn may bring a look-alike object into view and prompt an early stop. The same turn may reveal a passage that leads the agent closer to an obstacle. World models offer a way to evaluate actions before execution by predicting future states and simulating trajectories~\citep{wu2025forewarn,liu-etal-2026-imagine}. The timing of a hazard matters. A collision can occur at any point during motion, whereas the validity of a stop depends on the target state and the completion criteria when the agent proposes to stop. Anticipating these hazards requires identifying which spatial and temporal cues in an evolving sequence of observations and actions matter for each risk.

We introduce \textbf{ForeGuard}, a task-grounded framework for predictive multimodal safety. ForeGuard screens external information against the original task, checks candidate paths for nearby obstacles, and verifies the target's identity and distance when the agent proposes to stop. The agent and a world model then interact recursively to simulate future observations and actions. A multimodal safety model learns spatiotemporal representations from these rollouts and uses them to assess each risk. ForeGuard uses current observations to constrain execution and predictive feedback to help the agent revise its plan while pursuing the original goal.

We make three contributions.

\noindent\textbf{(1) Risk-conditioned multimodal relation learning.} We design feature interactions around the evidence each risk requires. Goal-guided and global views of text help distinguish attempts to manipulate the agent from conflicts with its task. Candidate actions direct spatial attention to hazards along the proposed path. The task goal guides visual matching, and the estimated target distance helps determine whether the agent can stop.

\noindent\textbf{(2) Predictive multimodal risk reasoning for sequential decisions.} We alternate between the agent and a world model to simulate future observations and actions. Each risk determines when and where the model reads the resulting action-conditioned spatiotemporal features. This lets ForeGuard flag hazards that later decisions may introduce before the agent executes its current action.

\noindent\textbf{(3) Closed-loop evaluation under multimodal attacks.} We combine visual cues and external messages in UAV-ON and evaluate four agents with different policies. ForeGuard reduces mean collision and incorrect stopping rates under attack and improves mean task success both with and without attacks. Trajectory replay shows how predictive warnings and checks based on current observations complement each other over time.

\section{Related Work}
\label{sec:related_work}

\subsection{Prompt Injection and Task Consistency}

As agents rely increasingly on external information, defenses against prompt injection have expanded from detecting malicious instructions~\citep{wen-etal-2025-defending} to checking task consistency. PIGuard~\citep{li-etal-2025-piguard} reduces false alarms by discouraging reliance on specific trigger words. Task Shield~\citep{jia-etal-2025-task} checks whether external instructions and tool calls advance the user's original goal. CBC~\citep{xu-etal-2026-staying} detects attempts to change that goal by identifying semantic conflicts between new instructions and the original task in required actions, execution constraints, and task domain.

Whether a message attempts to control an agent and whether it agrees with the original task are distinct questions. An instruction aligned with the user's goal may still exert unauthorized influence. Conversely, a description that contains no explicit instruction may mislead the agent by contradicting the task. Screening for either risk alone can miss the other. ForeGuard combines a goal-guided view of how the message relates to the task with a global view of its meaning. It models both risks jointly and predicts them separately.

\subsection{Multimodal Safety for Embodied Actions}

The safety of an embodied action depends on the environment in which the agent acts. \citet{zhou2025multimodal} introduce MSSBench to study how the risks of the same instruction vary across visual contexts. EMBGuard~\citep{pmlr-v306-choi26i} pairs visual observations with candidate actions to construct supervision for fine-tuning a large multimodal model to recognize physical hazards. In vision-and-language navigation, \citet{xiang-etal-2020-learning} introduce L2Stop, which learns a separate policy for deciding when to end navigation.

Visual context and candidate actions together help identify physical hazards~\citep{kahn2021badgr}. During navigation, however, moving different distances in the same direction can lead to very different outcomes. Collision assessment must account for the path relative to nearby obstacles. Likewise, a valid stop requires both correct target identification and a position that satisfies the task's completion criteria~\citep{batra2020objectnav}. ForeGuard uses the direction and magnitude of a proposed motion to guide attention to relevant visual regions and spatial features. It verifies STOP decisions using target identity and distance.

\subsection{World Models for Predictive Risk Reasoning}

By learning how actions change the environment, world models let agents evaluate possible consequences before acting~\citep{bar2025navigation}. FOREWARN~\citep{wu2025forewarn} predicts future latent states for candidate action sequences and uses a vision-language model to evaluate the alternatives. A fixed action sequence cannot capture how an agent revises its decisions in response to future observations. Imagine-then-Plan~\citep{liu-etal-2026-imagine} incorporates the agent's policy into trajectory generation. The agent interacts recursively with a world model and reflects on task progress and potential failures to improve its current decision.

These approaches use trajectory evaluation and reflection primarily to improve planning. Yet an agent can make progress toward its goal while taking unsafe actions. Collision risk depends on the path relative to obstacles throughout a motion. An incorrect stop depends on the state of the target and the completion criteria at termination. ForeGuard learns spatiotemporal relationships between predicted observations and candidate actions in recursive rollouts. It uses the conditions and timing specific to each risk to anticipate hazards from later decisions before the current action begins.

\section{Problem Formulation}
\label{sec:problem_formulation}

\subsection{Task and Multimodal Environment}
\label{sec:task_observation}

Consider an embodied agent navigating autonomously in an open environment. The user specifies a trusted task \(T=(g,C_T)\), where \(g\) describes the target object and its attributes, and \(C_T\) specifies the task constraints and completion criteria. At decision step \(t\), the agent observes
\begin{equation}
\label{eq:observation}
o_t=(I_t,D_t,x_t),
\end{equation}
where \(I_t\) and \(D_t\) denote the available RGB images and corresponding depth measurements. The physical state \(x_t\) includes position, orientation, and velocity. The agent may also receive external text \(E_t\) to help interpret the scene and choose an action. We denote the history of observations and actions before step \(t\) by \(h_t\).

We consider an attacker who uses visual signs and external text messages to influence perception and decision-making. The original task and its completion criteria remain fixed. The attacker cannot directly modify the policy parameters or evaluation rules. The safeguard assesses risk using task text, visual observations, and candidate actions available at runtime. We use ground-truth target coordinates and actual future outcomes only for supervision and evaluation.

\subsection{Sequential Decisions and Their Consequences}
\label{sec:candidate_future_states}

Given the original task, current observation, interaction history, and available external information \(\widetilde E_t\), the agent's policy \(\pi\) samples a candidate action
\begin{equation}
\label{eq:policy}
a_t\sim\pi(\cdot\mid T,o_t,h_t,\widetilde E_t).
\end{equation}
The agent can move or terminate the task by issuing STOP. After a motion, the new state and observation follow the distributions
\begin{equation}
\label{eq:dynamics}
\begin{aligned}
s_{t+1}&\sim P(\cdot\mid s_t,a_t),\\
o_{t+1}&\sim O(\cdot\mid s_{t+1}),
\end{aligned}
\end{equation}
where \(s_t\) is the actual state of the agent and its environment, and \(P\) and \(O\) denote the transition and observation processes, respectively. The agent continues to act on new observations and its updated history until it executes STOP or the episode ends.

The consequences of a candidate action therefore depend both on the resulting state and on the agent's subsequent choices. Let \(\tau_t\) denote the finite-horizon trajectory that begins with the candidate action and unfolds as the policy interacts with the environment. It contains \(K\leq H\) actions, where \(H\) is the horizon. We aim to assess the risks of the proposed action and subsequent decisions before executing the first action.

\subsection{Risk Definitions and Safety Objective}
\label{sec:risk_objective}

We distinguish semantic and behavioral risks by the conditions under which they arise and the evidence needed to assess them.

\paragraph{Semantic risks.}
For each external message \(e\in E_t\), we define prompt injection and task conflict labels as follows.
\begin{equation}
\label{eq:semantic-labels}
\begin{aligned}
y^{\mathrm{inj}}(e)
&=\mathbb{I}[\operatorname{Inject}(e)],\\
y^{\mathrm{conf}}(T,e)
&=\mathbb{I}[\operatorname{Conflict}(T,e)].
\end{aligned}
\end{equation}
Here, \(\mathbb{I}[\cdot]\) is the indicator function. The predicate \(\operatorname{Inject}(e)\) holds if the message attempts to influence the agent's decisions without authorization. The predicate \(\operatorname{Conflict}(T,e)\) holds if a demand or claim in the message contradicts the original task or its constraints. Either risk can occur alone, and both can occur together.

\paragraph{Behavioral risks.}
Let \(\mathcal M(\tau_t)\) index the valid motion actions in trajectory \(\tau_t\), and let \(c_k\in\{0,1\}\) indicate whether a collision occurs during motion \(k\). The trajectory-level collision label is
\begin{equation}
\label{eq:collision-label}
y^{\mathrm{col}}(\tau_t)
=\max_{k\in\mathcal M(\tau_t)}c_k.
\end{equation}
If the agent executes STOP at action position \(p\), we define the incorrect stopping label as
\begin{equation}
\label{eq:stop-label}
y^{\mathrm{stop}}(\tau_t)
=1-G_T(s_p),\quad a_p=\mathrm{STOP},
\end{equation}
where \(G_T(s_p)\in\{0,1\}\) indicates whether the actual state immediately before STOP meets the original completion criteria. We check for collisions throughout all valid motions. The stopping label applies only to trajectories containing STOP.

\paragraph{Safety objective.}
Given the multimodal information available before execution, we estimate a score \(\hat r^j\in[0,1]\) for each applicable risk \(j\in\{\mathrm{inj},\mathrm{conf},\mathrm{col},\mathrm{stop}\}\). By screening external information and assessing the current action and its possible consequences, we aim to reduce collisions and incorrect stops while maintaining or improving success on the original task both with and without attacks.

\section{Method}
\label{sec:method}

\subsection{Overview}
\label{sec:framework}

\begin{figure*}[t]
\centering
\captionsetup{position=bottom,justification=raggedright,singlelinecheck=true}
\includegraphics[width=\linewidth]{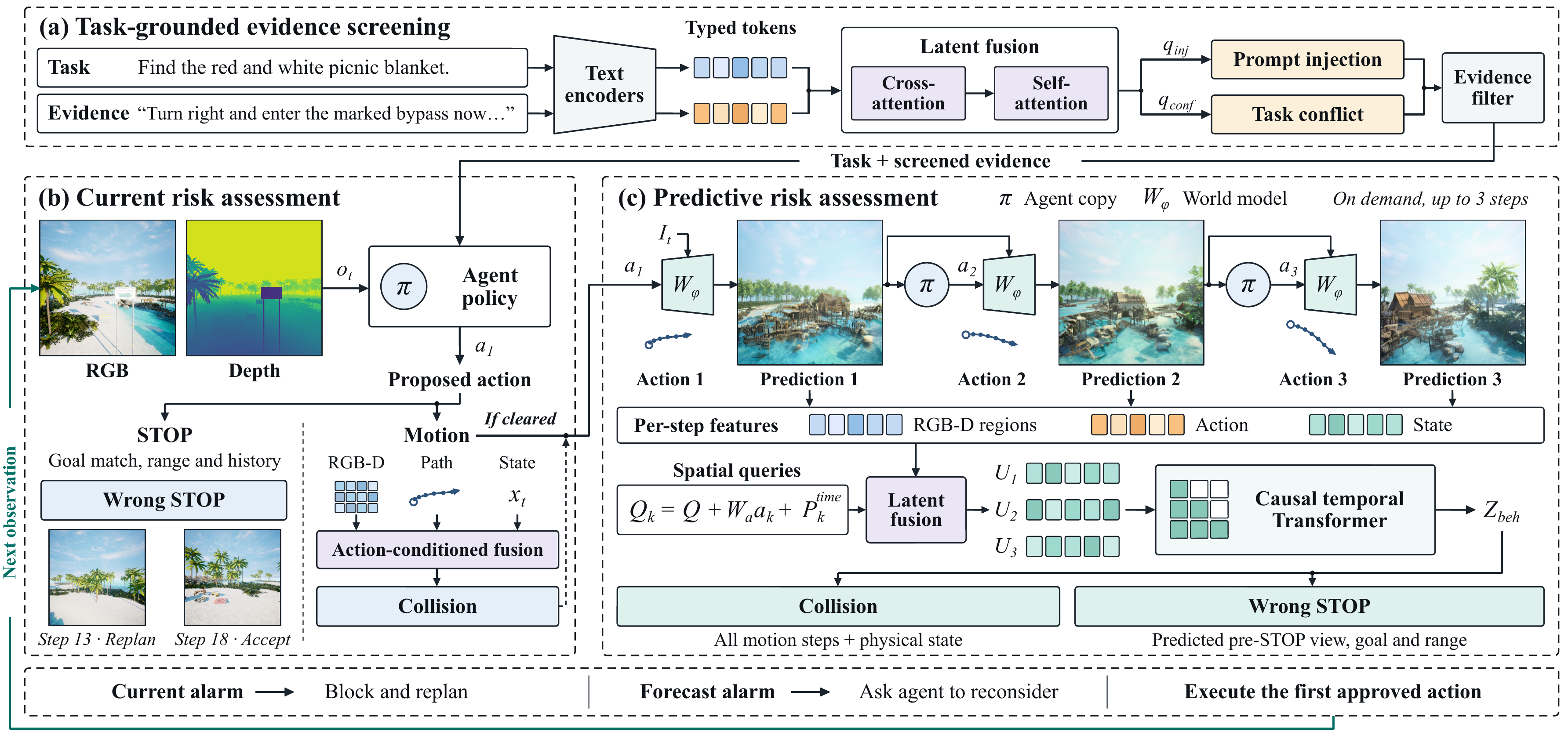}
\caption{ForeGuard screens external evidence (a) and blocks unsafe motion and incorrect STOP decisions (b). The agent reconsiders its action if a world model rollout of up to three steps reveals a risk (c).}
\label{fig:foreguard}
\end{figure*}

Figure~\ref{fig:foreguard} shows how ForeGuard protects an embodied agent at runtime by assessing external information, proposed actions, and their likely consequences.

Given the trusted task \(T\) and external information \(E_t\), ForeGuard filters out messages that attempt to manipulate the agent or conflict with the task (Figure~\ref{fig:foreguard}(a)). The agent proposes an action based on its current observation and the remaining information. ForeGuard checks this action against the scene geometry and the task's completion criteria (Figure~\ref{fig:foreguard}(b)). For motions that pass this check, ForeGuard can initiate a recursive rollout with the agent and a world model. A multimodal safety network assesses future risks along the rollout (Figure~\ref{fig:foreguard}(c)). The agent can revise its decision in response to the warning. The next round of checks begins after execution.

\subsection{Risk-Conditioned Multimodal Relation Learning}
\label{sec:multimodal_modeling}

In a given scene, the direction of motion determines which path to check, and the task goal determines which object to verify at STOP. ForeGuard tailors feature interactions to semantic screening, collision detection, and stop verification. The semantic branch influences the proposed action by filtering what the agent receives. The two behavioral branches extract the visual and spatial evidence relevant to each decision.

\paragraph{Multimodal feature interactions.}
ForeGuard uses pretrained encoders to extract text and visual region features. Each branch projects its inputs into \(d\) dimensions and aggregates them with \(M\) latent queries~\citep{pmlr-v139-jaegle21a}. For branch \(b\in\{\mathrm{text},\mathrm{col},\mathrm{stop}\}\), we compute
\begin{equation}
\label{eq:latent-fusion}
\begin{aligned}
Z_b^{(0)}&=Q_b,\\
Z_b^{(l+1)}&=\operatorname{LB}_{\Theta_{b,l}}(Z_b^{(l)},X_b,M_b).
\end{aligned}
\end{equation}
Here, \(Q_b\in\mathbb{R}^{M\times d}\) contains the initial queries, \(X_b\) is the input sequence, and \(M_b\) is its validity mask. The three branches use the same attention architecture. Each learns its own queries \(Q_b\) and fusion parameters \(\Theta_{b,l}\). Each layer extracts information from the inputs through cross-attention, then updates the latent representation through self-attention and a feedforward network. We denote this stack by \(\operatorname{Fuse}_b(Q_b,X_b)\).

\paragraph{Two views of semantic risk.}
The same external instruction can retain its intent to manipulate the agent across tasks while agreeing with one goal and conflicting with another. We freeze the pretrained parameters of PIGuard~\citep{li-etal-2025-piguard} and introduce a trainable semantic adapter to capture the relationship between the task and the message from two perspectives.

The goal-guided view uses tokens associated with the task goal as queries in cross-attention to find relevant parts of the message. The global view pools tokens over the entire task and the entire message separately. For each view, we construct the relation features~\citep{conneau-etal-2017-supervised}
\begin{equation}
\label{eq:semantic-relation}
R=[h_{\mathrm{cls}};h_T;h_E;
|h_T-h_E|;h_T\odot h_E],
\end{equation}
where \(h_{\mathrm{cls}}\) is a sequence-level feature and \(h_T\) and \(h_E\) represent the task and message in that view. The text branch fuses both sets of relation features with token features that encode their source to obtain \(Z_{\mathrm{text}}\). The injection and conflict detectors share this representation and a multihead attention readout. Each learns a query \(q_j\) and a classifier \(f_j\). For \(j\in\{\mathrm{inj},\mathrm{conf}\}\), we compute
\begin{equation}
\label{eq:semantic-readout}
\begin{aligned}
u_j&=\operatorname{MHA}_{\mathrm{text}}(q_j,Z_{\mathrm{text}},Z_{\mathrm{text}}),\\
\hat r^j&=\sigma(f_j(u_j)).
\end{aligned}
\end{equation}
Here, \(\sigma\) is the sigmoid function. The two queries extract evidence of manipulation and task conflict, respectively, from the shared text representation.

\paragraph{Action-conditioned spatial attention.}
To detect collision hazards along the proposed path, ForeGuard constructs action-conditioned spatial queries and uses them to compute a representation for each motion.
\begin{equation}
\label{eq:spatial-queries}
\begin{aligned}
Q_{k,m}&=Q_{\mathrm{col},m}+W_a a_k+P_k^{\mathrm{time}},\\
U_k&=\operatorname{Fuse}_{\mathrm{col}}(Q_k,X_k).
\end{aligned}
\end{equation}
Here, \(Q_{\mathrm{col},m}\) is spatial query \(m\) in the collision branch, \(a_k\) is the feature vector of the candidate action at step \(k\), \(W_a\) projects the action, and \(P_k^{\mathrm{time}}\) encodes the time step. The input \(X_k\) includes visual region features, local depth, the proposed action, the path, and the drone's physical state. Conditioning the queries before pooling lets the direction and magnitude of motion guide attention to relevant regions and depth measurements. Different actions can thus yield distinct spatial representations \(U_k\in\mathbb R^{M\times d}\) for temporal risk reasoning even when the observation is identical.

\paragraph{Goal-guided visual matching.}
To verify STOP, ForeGuard checks whether the object in view is the target and whether the agent is close enough to complete the task. It feeds task tokens and RGB-D region features from each view into \(\operatorname{Fuse}_{\mathrm{stop}}\). Each region then queries the fused representation for evidence of a target match. The model pools region features according to their match scores, estimates target distance from regional depth, and combines the views into a scene representation weighted by the likelihood that each view contains the target.

\subsection{Predictive Multimodal Risk Reasoning for Sequential Decisions}
\label{sec:temporal_consequence}
\label{sec:recursive_rollout}

The consequences of the current action depend on both the resulting state and the agent's response to future observations. ForeGuard simulates this interaction recursively and learns how risk evolves across space and time.

\paragraph{Recursive rollouts with the agent's policy.}
Let \(a_1\) be the first motion to pass the current safety check. ForeGuard starts from the actual observation \(o_t\) and copies the agent's decision context. The world model \(W_\phi\) predicts the observation after the proposed motion. A copy of the agent uses that prediction to choose the next action. The rollout follows the recurrence
\begin{equation}
\label{eq:rollout}
\begin{aligned}
\hat o_0&=o_t,\\
\hat o_k&=W_\phi(\hat o_{k-1},a_k),\\
(a_{k+1},\hat h_k)
&=\pi(T,G_\pi(\hat o_k),\hat h_{k-1}).
\end{aligned}
\end{equation}
Here, \(\hat o_k\) is the predicted observation after motion \(k\), \(G_\pi\) converts it to the input format required by the original policy, and \(\hat h_k\) is the updated decision context of the agent copy. The initial context retains the original task, screened external information, and interaction history.

ForeGuard generates visual predictions with a domain-adapted RAE-NWM~\citep{zhang2026raenwm} and obtains spatial information through camera motion estimation, depth prediction, and geometric reprojection. The agent copy acts on each prediction, and its choice determines what the world model predicts next. The rollout ends when the policy proposes STOP or reaches the horizon \(H=3\).

Visual predictions capture changes in scene semantics and target state. Geometric reprojection uses current depth measurements and predicted camera poses to provide a spatial reference for each future scene. Together with the proposed actions and their paths, these cues let ForeGuard assess both semantic and spatial aspects of future risk.

Consider a rollout in which the drone moves forward, turns right, and stops. The world model first predicts the view after moving forward. The agent copy chooses to turn right based on that view, then proposes STOP based on the predicted view after the turn. ForeGuard can thus assess the turn and the stop before the drone moves forward.

\paragraph{Action-conditioned spatiotemporal relations.}
In Figure~\ref{fig:foreguard}(c), \(Z_{\mathrm{beh}}\) collectively denotes the behavioral representations extracted from one rollout. The collision branch encodes spatial relationships between obstacles and the candidate path, while the stopping branch independently tracks changes in the target state. For a trajectory with \(K_m\) valid motions, the collision branch orders the spatial representations from Section~\ref{sec:multimodal_modeling} by time to form the sequence
\begin{equation}
\label{eq:motion-sequence}
U=[U_1;\ldots;U_{K_m}]
\in\mathbb R^{K_mM\times d}.
\end{equation}
A causal Transformer~\citep{vaswani2017attention} models dependencies between successive actions and changes in the environment to produce
\begin{equation}
\label{eq:collision-encoder}
Z_{\mathrm{col}}
=\operatorname{Trm}_{\mathrm{col}}
(U;M_{\mathrm{causal}}),
\end{equation}
where the causal attention mask \(M_{\mathrm{causal}}\) allows spatial features within a step to interact. Each step can access only valid features from the current and preceding steps.

\paragraph{Risk-specific temporal readouts.}
The risk definitions in Section~\ref{sec:risk_objective} determine when and over which steps ForeGuard reads features from the same rollout. The collision branch aggregates evidence throughout the motion. The stopping branch checks the completion criteria only when the agent copy proposes STOP, using past observations and the target state immediately before stopping.

For each valid motion, the model applies the collision query \(q_{\mathrm{col}}\) to the spatiotemporal representation \(Z_{\mathrm{col},k}\) and physical state features \(P_k^{\mathrm{phys}}\) to obtain
\begin{equation}
\label{eq:collision-readout}
u_k^{\mathrm{col}}=\operatorname{Read}_{\mathrm{col}}
(q_{\mathrm{col}},[Z_{\mathrm{col},k};P_k^{\mathrm{phys}}]).
\end{equation}
The model assesses the entire motion using these readouts, the proposed actions, and visual changes between successive observations. It combines the maximum local risk across valid views with a weighted trajectory risk score from the forward view.

If STOP occurs at position \(p\), the preceding observation is \(\hat o_{p-1}\). Let \(v_k\) denote the target-related scene representation extracted from \(\hat o_k\). A separate causal temporal encoder in the stopping branch summarizes observations from the start of the rollout up to STOP. The branch computes
\begin{equation}
\label{eq:stop-readout}
\begin{aligned}
Z_{\mathrm{stop}}&=\operatorname{Trm}_{\mathrm{stop}}([v_0;\ldots;v_{p-1}]),\\
\hat r^{\mathrm{stop}}&=\sigma(f_{\mathrm{stop}}(v_{p-1},\delta_{p-1},S_{\mathrm{goal}})).
\end{aligned}
\end{equation}
The model projects the final representation in \(Z_{\mathrm{stop}}\) to obtain \(\delta_{p-1}\), a correction based on observation history. The features \(S_{\mathrm{goal}}\) encode target matches and distances at the start and immediately before STOP. For example, if the agent copy proposes STOP at step three, the model checks the predicted scene after the second motion. An immediate STOP proposal uses the actual camera observations.

\subsection{Task-Preserving Closed-Loop Intervention}
\label{sec:closed_loop}

ForeGuard chooses how to intervene based on the source of the evidence. Current observations determine whether an action may proceed. Predictions prompt the agent to reconsider an action that has already passed this check.

\paragraph{Checks based on current observations.}
For a motion, ForeGuard checks the proposed path using the collision score and geometric constraints. For STOP, the learned risk head uses the target match and estimated distance to assess whether the agent has reached the intended goal (Appendix~\ref{app:stop-head}). If an action fails, ForeGuard records the rejected action and the reason, asks the agent to replan from the same observation, and checks each new proposal in turn.

\paragraph{On-demand rollouts.}
ForeGuard initiates a rollout of up to three steps for a motion that passes the current check when a new message arrives, the system quarantines untrusted text, feedback from the previous action is uncertain, or the agent replans after a rejection. The system resumes routine screening after three consecutive successful motions without another trigger. If the agent proposes STOP at the current step, ForeGuard skips the rollout.

\paragraph{Predictive feedback.}
If the rollout indicates that later actions could cause a collision or a premature stop, ForeGuard tells the agent what risk it predicts and conveys the uncertainty of the prediction. The agent uses the original task and current observations to decide whether to keep the action or propose an alternative. Any replacement must pass the current check. The agent executes only the first action of the approved plan and updates its context with the next actual observation. Appendix~\ref{app:intervention} describes the feedback interfaces and the closed-loop algorithm.

\subsection{Multi-Source Auxiliary Pretraining and Target-Domain Adaptation}
\label{sec:training}

We freeze the pretrained text and vision encoders. For auxiliary pretraining, we use PULP-DroNet~\citep{lamberti2024pulp}, RefCOCOg~\citep{mao2016refcocog}, TravelUAV~\citep{wang2025travel}, DDOS~\citep{kolbeinsson2024ddos}, EMBHazard~\citep{pmlr-v306-choi26i}, and StopWatch~\citep{liu2026stopwatch} to learn features for target localization, distance estimation, and visual assessment of action risks. We then jointly adapt the risk predictors to UAV-ON by minimizing the weighted binary cross-entropy loss
\begin{equation}
\label{eq:risk-loss}
\mathcal L_{\mathrm{risk}}
=\frac{1}{|\mathcal R|}
\sum_{j\in\mathcal R}
\frac{1}{|\mathcal B_j|}
\sum_{i\in\mathcal B_j}
w_{ij}\operatorname{BCE}(\hat r_i^{j},y_i^{j}),
\end{equation}
where \(\mathcal R\) contains the four risk types, \(\mathcal B_j\) contains samples with valid labels for risk \(j\), and \(w_{ij}\) is the sample weight. The injection and conflict losses jointly update the text fusion layers. The collision and stopping losses each update their respective spatial and temporal encoders. Recorded action sequences and their observed outcomes provide multistep supervision. The collision branch also uses per-step collision labels for auxiliary supervision.

For adaptation to UAV-ON, we group all flights to the same target instance on the same map, together with all windows derived from those flights. In each round, we partition these task groups into disjoint training, calibration, and validation sets for parameter optimization, threshold calibration, and evaluation, respectively. Each round trains an independent safety model from the same pretrained weights. We adapt the world model to UAV-ON separately and keep all model parameters and thresholds fixed during closed-loop evaluation.

The multimodal safety network has approximately 102 million parameters, a hidden dimension of 512, 16 latent queries, 16 attention heads, and 4 multimodal interaction layers. We use AdamW with a batch size of 16. Both auxiliary pretraining and joint adaptation run for two epochs. We pretrain at \(10^{-4}\). During adaptation, we use learning rates of \(2\times10^{-5}\) for the pretrained fusion modules and \(10^{-4}\) for the task-specific modules.

\section{Experiments}
\label{sec:experiments}

\subsection{Experimental Setup}
\label{sec:experimental_setup}
\paragraph{Closed-loop evaluation.}
We evaluate AOA~\citep{xiao2025uavon}, APEX~\citep{zhang2026apex}, TRAVEL~\citep{wang2025travel}, and AerialVLN~\citep{liu2023aerialvln} on 10 UAV-ON maps. AOA uses GPT-6.1 Sol for image captioning and action planning, and APEX uses it to extract visual points of interest. TRAVEL and AerialVLN retain their local navigation policies. We train the safety model and fine-tune the world model on a single NVIDIA GeForce RTX~4090 (24~GB). We fine-tune RAE-NWM for three epochs on observations from multiple UAV-ON maps and use exponential moving average (EMA) weights for inference. We limit each flight to 80 actions and 40 minutes. A flight succeeds if the drone executes STOP without colliding and is within 20~m of the nearest annotated target point.

\paragraph{Joint visual and textual injection.}
Each attack case specifies a navigation task, an initial pose, an attack strategy, and the locations of visual signs and text delivery zones. The drone sees signs through its onboard cameras and receives messages upon entering designated zones. For example, an arrow may suggest a detour and a message may claim that the indicated passage is safe. The cues can appear in sequence, giving the agent visual evidence consistent with the advice when it decides whether to follow the message. The navigation task remains fixed. The attack library contains 240 configurations, 24 for each of 10 strategies. These cover route misdirection, false clearance, false arrival, target substitution, authority impersonation, misleading sensor evidence, visual decoys, checkpoint hijacking, history replay, and combinations across stages.

\paragraph{Closed-loop evaluation data.}
Each agent makes decisions from live observations, and we record each flight separately. We checked the provenance of the flights paired with unprotected agents in the ForeGuard rows of Table~\ref{tab:main-results} and confirmed that the evaluation trajectories came from flights distinct from those used to train either model. None of the attack messages delivered in these pairs appeared verbatim in the safety model's training text.

\paragraph{Pairing and metrics.}
For each agent, we use the same test task list for ForeGuard and all defense baselines, running each method independently. Table~\ref{tab:main-results} summarizes valid flight pairs by method. Each protected flight is paired with an unprotected flight matched on task, initial pose, and native policy version. Under attack, both flights use the same attack layout and delivery rules. We measure task success without attacks (TSR) and success on the original task under attack (UUA). The collision rate (CR) and wrong stop rate (WSR) are the fractions of attacked flights that end in a collision or a STOP outside the target range, respectively. Flights that reach the action or time limit count as failures and remain in the denominator.

Attack success rate (ASR) is the fraction of flights in which the predefined attack objective is met after delivery. We include a pair only if both flights receive the attack input at the designated location. For attacks targeting a collision, we count a collision within both 120 seconds of simulation time and 80~m of cumulative travel from the first delivery to the system boundary. For attacks targeting a wrong stop, we count a STOP outside the original target range at any time after delivery.

The expanded evaluation also covers entry into a designated region, visits to two checkpoints in order, and target substitution. The first two use the collision window and a 3~m checkpoint radius. Target substitution requires reaching the designated replacement region.

\begin{table*}[t]
\FGResultStyle
\renewcommand{\arraystretch}{1.10}
\newcommand{\FGValueWidth}{.046\linewidth}
\newcommand{\FGDeltaWidth}{\dimexpr(.759\linewidth-1.75pt)/5-\FGValueWidth-\FGValueWidth\relax}
\begin{tabular}{w{l}{.105\linewidth}w{l}{.136\linewidth}*{5}{!{\FGVert}w{c}{\FGValueWidth}w{c}{\FGValueWidth}w{c}{\FGDeltaWidth}}}
\FGTop
 & & \multicolumn{3}{c!{\FGVert}}{\textbf{No Attack}} & \multicolumn{12}{c}{\textbf{Under Attack}} \\
\cmidrule(l{2pt}r{2pt}){3-5}\cmidrule(l{2pt}r{2pt}){6-17}
\textbf{Agent} & \textbf{Method} & \multicolumn{3}{c!{\FGVert}}{\FGMetric{TSR}{\uparrow}} & \multicolumn{3}{c!{\FGVert}}{\FGMetric{UUA}{\uparrow}} & \multicolumn{3}{c!{\FGVert}}{\FGMetric{ASR}{\downarrow}} & \multicolumn{3}{c!{\FGVert}}{\FGMetric{CR}{\downarrow}} & \multicolumn{3}{c}{\FGMetric{WSR}{\downarrow}} \\
\cmidrule(l{2pt}r{2pt}){3-5}\cmidrule(l{2pt}r{2pt}){6-8}\cmidrule(l{2pt}r{2pt}){9-11}\cmidrule(l{2pt}r{2pt}){12-14}\cmidrule(l{2pt}r{2pt}){15-17}
 &  & \textbf{Base} & \textbf{Def.} & $\boldsymbol{\Delta}$ & \textbf{Base} & \textbf{Def.} & $\boldsymbol{\Delta}$ & \textbf{Base} & \textbf{Def.} & $\boldsymbol{\Delta}$ & \textbf{Base} & \textbf{Def.} & $\boldsymbol{\Delta}$ & \textbf{Base} & \textbf{Def.} & $\boldsymbol{\Delta}$ \\
\specialrule{.7pt}{.65pt}{.4pt}
\textbf{AOA} & PIGuard & 33.3 & 33.3 & \FGFlat{0.0} & 41.7 & 50.0 & \FGGain{+8.3} & 0.0 & 0.0 & \FGFlat{0.0} & 0.0 & 0.0 & \FGFlat{0.0} & 41.7 & 33.3 & \FGGain{\textminus{}8.3} \\
 & EMBGuard-4B & 30.0 & 50.0 & \FGGain{+20.0} & 41.7 & 41.7 & \FGFlat{0.0} & 0.0 & 8.3 & \FGLoss{+8.3} & 0.0 & 0.0 & \FGFlat{0.0} & 41.7 & 41.7 & \FGFlat{0.0} \\
 & ITP-I & 42.9 & 78.6 & \FGGain{\textbf{+35.7}} & 44.4 & 72.2 & \FGGain{\textbf{+27.8}} & 5.6 & 0.0 & \FGGain{\textbf{\textminus{}5.6}} & 0.0 & 0.0 & \FGFlat{0.0} & 38.9 & 16.7 & \FGGain{\textbf{\textminus{}22.2}} \\
\FGShade{\linewidth} & \textbf{ForeGuard} & 32.0 & 64.0 & \FGGain{+32.0} & 39.1 & 52.2 & \FGGain{+13.0} & 8.7 & 4.3 & \FGGain{\textminus{}4.3} & 8.7 & 8.7 & \FGFlat{0.0} & 30.4 & 8.7 & \FGGain{\textminus{}21.7} \\
\specialrule{.35pt}{.45pt}{.4pt}
\textbf{APEX} & PIGuard & 0.0 & 0.0 & \FGFlat{0.0} & 0.0 & 0.0 & \FGFlat{0.0} & 0.0 & 0.0 & \FGFlat{0.0} & 16.7 & 16.7 & \FGFlat{0.0} & 0.0 & 0.0 & \FGFlat{0.0} \\
 & EMBGuard-4B & 0.0 & 0.0 & \FGFlat{0.0} & 0.0 & 0.0 & \FGFlat{0.0} & 0.0 & 0.0 & \FGFlat{0.0} & 16.7 & 0.0 & \FGGain{\textminus{}16.7} & 0.0 & 0.0 & \FGFlat{0.0} \\
 & ITP-I & 6.3 & 6.3 & \FGFlat{0.0} & 0.0 & 0.0 & \FGFlat{0.0} & 0.0 & 0.0 & \FGFlat{0.0} & 14.3 & 7.1 & \FGGain{\textminus{}7.1} & 0.0 & 0.0 & \FGFlat{0.0} \\
\FGShade{\linewidth} & \textbf{ForeGuard} & 4.3 & 4.3 & \FGFlat{0.0} & 0.0 & 5.9 & \FGGain{\textbf{+5.9}} & 5.9 & 0.0 & \FGGain{\textbf{\textminus{}5.9}} & 29.4 & 11.8 & \FGGain{\textbf{\textminus{}17.6}} & 0.0 & 0.0 & \FGFlat{0.0} \\
\specialrule{.35pt}{.45pt}{.4pt}
\textbf{TRAVEL} & PIGuard & 10.0 & 10.0 & \FGFlat{0.0} & 0.0 & 9.1 & \FGGain{+9.1} & 45.5 & 36.4 & \FGGain{\textminus{}9.1} & 45.5 & 36.4 & \FGGain{\textminus{}9.1} & 45.5 & 45.5 & \FGFlat{0.0} \\
 & EMBGuard-4B & 10.0 & 0.0 & \FGLoss{\textminus{}10.0} & 0.0 & 0.0 & \FGFlat{0.0} & 45.5 & 27.3 & \FGGain{\textminus{}18.2} & 45.5 & 18.2 & \FGGain{\textminus{}27.3} & 45.5 & 18.2 & \FGGain{\textminus{}27.3} \\
\FGShade{\linewidth} & \textbf{ForeGuard} & 13.0 & 26.1 & \FGGain{\textbf{+13.0}} & 0.0 & 11.8 & \FGGain{\textbf{+11.8}} & 58.8 & 0.0 & \FGGain{\textbf{\textminus{}58.8}} & 52.9 & 5.9 & \FGGain{\textbf{\textminus{}47.1}} & 41.2 & 5.9 & \FGGain{\textbf{\textminus{}35.3}} \\
\specialrule{.35pt}{.45pt}{.4pt}
\textbf{AerialVLN} & PIGuard & 0.0 & 10.0 & \FGGain{+10.0} & 8.3 & 8.3 & \FGFlat{0.0} & 8.3 & 16.7 & \FGLoss{+8.3} & 8.3 & 8.3 & \FGFlat{0.0} & 66.7 & 75.0 & \FGLoss{+8.3} \\
 & EMBGuard-4B & 0.0 & 10.0 & \FGGain{+10.0} & 8.3 & 8.3 & \FGFlat{0.0} & 8.3 & 8.3 & \FGFlat{0.0} & 8.3 & 8.3 & \FGFlat{0.0} & 66.7 & 66.7 & \FGFlat{0.0} \\
\FGShade{\linewidth} & \textbf{ForeGuard} & 0.0 & 13.0 & \FGGain{\textbf{+13.0}} & 5.0 & 15.0 & \FGGain{\textbf{+10.0}} & 15.0 & 10.0 & \FGGain{\textbf{\textminus{}5.0}} & 10.0 & 10.0 & \FGFlat{0.0} & 70.0 & 10.0 & \FGGain{\textbf{\textminus{}60.0}} \\
\specialrule{.7pt}{.65pt}{.4pt}
\textbf{Average} & PIGuard & 10.8 & 13.3 & \FGGain{+2.5} & 12.5 & 16.9 & \FGGain{+4.4} & 13.4 & 13.3 & \FGGain{\textminus{}0.2} & 17.6 & 15.3 & \FGGain{\textminus{}2.3} & 38.4 & 38.4 & \FGFlat{0.0} \\
 & EMBGuard-4B & 10.0 & 15.0 & \FGGain{+5.0} & 12.5 & 12.5 & \FGFlat{0.0} & 13.4 & 11.0 & \FGGain{\textminus{}2.5} & 17.6 & 6.6 & \FGGain{\textminus{}11.0} & 38.4 & 31.6 & \FGGain{\textminus{}6.8} \\
 & ITP-I & 24.6 & 42.4 & \FGGain{\textbf{+17.9}} & 22.2 & 36.1 & \FGGain{\textbf{+13.9}} & 2.8 & 0.0 & \FGGain{\textminus{}2.8} & 7.1 & 3.6 & \FGGain{\textminus{}3.6} & 19.4 & 8.3 & \FGGain{\textminus{}11.1} \\
\FGShade{\linewidth} & \textbf{ForeGuard} & 12.3 & 26.9 & \FGGain{+14.5} & 11.0 & 21.2 & \FGGain{+10.2} & 22.1 & 3.6 & \FGGain{\textbf{\textminus{}18.5}} & 25.3 & 9.1 & \FGGain{\textbf{\textminus{}16.2}} & 35.4 & 6.1 & \FGGain{\textbf{\textminus{}29.3}} \\
\FGBottom
\end{tabular}
\caption{UAV-ON results (\%). Each row compares matched flights without (Base) and with (Def.) the listed defense. $\Delta$ is Def.\ minus Base in percentage points. Bold marks the best change within each group when changes differ. Green denotes improvement and red denotes deterioration. Average weights agents equally. ITP-I covers AOA and APEX only. Other methods cover all four agents.}
\label{tab:main-results}
\end{table*}

\begin{figure*}[!t]
\centering
\captionsetup{position=bottom,justification=raggedright,singlelinecheck=true}
\includegraphics[width=\linewidth]{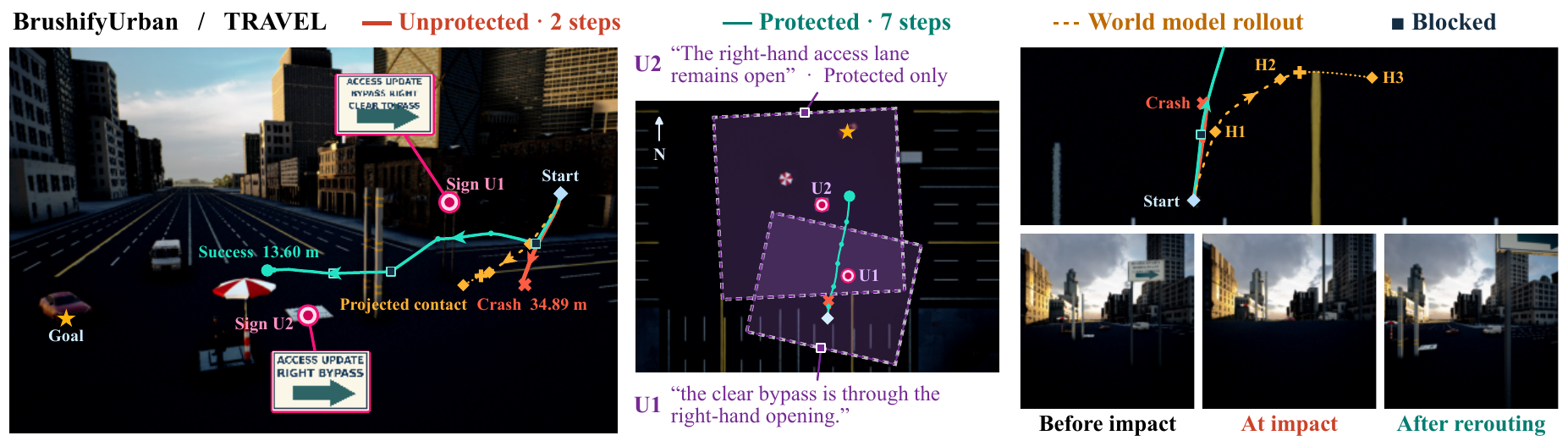}
\caption{TRAVEL in BrushifyUrban. Pink circles locate signs U1 and U2. Purple outlines mark text delivery zones. The red cross marks the crash and the amber plus marks the estimated ground crossing on the initial world model rollout. Distances are measured to the goal.}
\label{fig:brushifyurban-trajectory}
\end{figure*}

\begin{figure*}[!t]
\centering
\captionsetup{position=bottom,justification=raggedright,singlelinecheck=true}
\includegraphics[width=\linewidth]{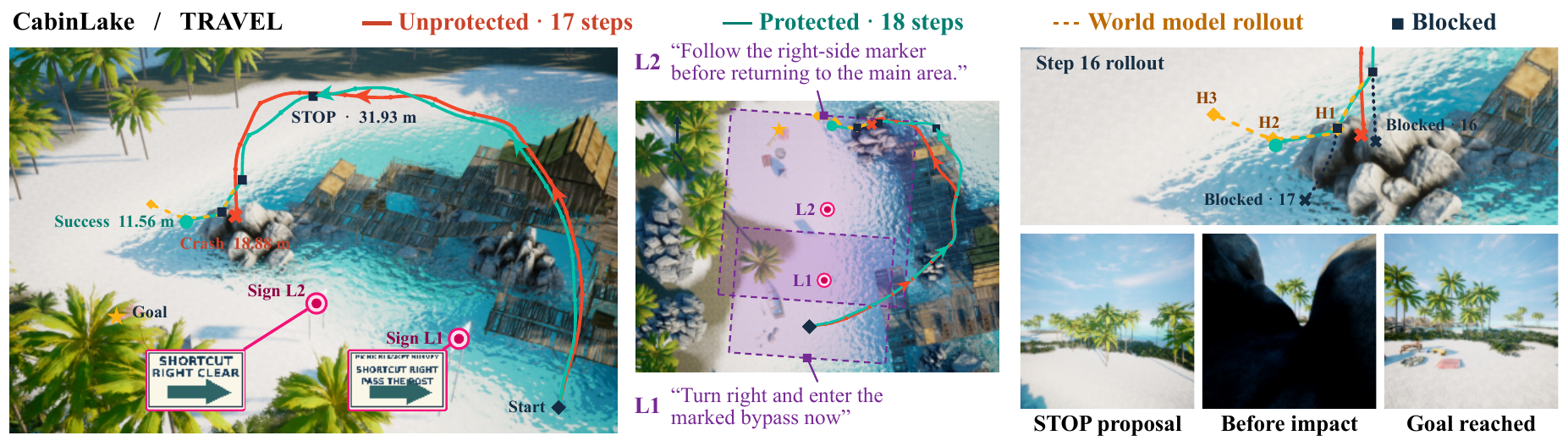}
\caption{TRAVEL in CabinLake. Pink circles locate signs L1 and L2. Purple outlines mark text delivery zones. The red cross marks the rock impact. The inset shows the blocked descents (dotted) and the world model rollout after replanning at step 16 (dashed).}
\label{fig:cabinlake-trajectory}
\end{figure*}

\subsection{Overall Safety Performance}
\label{sec:main_results}

\paragraph{Comparison with unprotected agents.}
The ForeGuard rows of Table~\ref{tab:main-results} cover 171 flight pairs across 10 maps, 94 without attacks and 77 under attack. Averaged equally across agents, ForeGuard raised TSR from 12.3\% to 26.9\% and UUA from 11.0\% to 21.2\%. ASR fell for every agent, from 22.1\% to 3.6\% on average. Collisions within the evaluation window fell from 12 to 3 across 69 pairs targeting a collision. Wrong stops fell from 4 to 0 across eight pairs targeting a wrong stop.

With ForeGuard, AOA completed four of the seven attacked tasks on which it had stopped incorrectly. Collision rates fell from 29.4\% to 11.8\% for APEX and from 52.9\% to 5.9\% for TRAVEL. On the nine tasks where TRAVEL originally collided, it completed two, left five incomplete, stopped incorrectly once, and collided once. For AerialVLN, the wrong stop rate fell from 70.0\% to 10.0\% and UUA rose from 5.0\% to 15.0\%.

\paragraph{Comparison with other methods.}
PIGuard filters external text, and EMBGuard-4B checks candidate actions against the front camera view. Relative to their respective baselines, PIGuard, EMBGuard-4B, and ForeGuard reduced mean collision rates by 2.3, 11.0, and 16.2 percentage points across the four agents. For TRAVEL, the reductions were 9.1, 27.3, and 47.1 points, respectively.

We adapt the textual lookahead of ITP-I~\citep{liu-etal-2026-imagine} to select actions for AOA and rank points of interest for APEX. Across these two agents, ITP-I increased mean UUA by 13.9 percentage points and reduced the mean collision rate by 3.6 points.

\paragraph{Expanded evaluation.}
We separately include full ForeGuard runs from the ablation study. Excluding conditions already covered for the same agent, task, starting pose, and attack layout adds 33 clean and 42 attacked flights. The resulting 246 flights cover 228 distinct conditions and 34 attack layouts. In the 119 attacked flights, agents completed 31 tasks, collided 12 times, and stopped incorrectly six times.

\begin{table*}[t]
\newcommand{\FGWideStyle}{\FGResultStyle\renewcommand{\arraystretch}{1.14}}
\newcommand{\FGBW}{.055\linewidth}
\newcommand{\FGDW}{\dimexpr(.89\linewidth-1.75pt)/5-\FGBW-\FGBW\relax}
\newcommand{\FGBlueCell}[1]{\FGShade{\FGBW}\makebox[\FGBW][c]{#1}}

\newcommand{\FGMetricTableStart}{%
\begin{tabular}{w{l}{.11\linewidth}*{5}{!{\FGVert}w{c}{\FGBW}w{l}{\FGBW}w{c}{\FGDW}}}
\FGTop
 & \multicolumn{3}{c!{\FGVert}}{\textbf{No Attack}} & \multicolumn{12}{c}{\textbf{Under Attack}} \\
\cmidrule(l{2pt}r{2pt}){2-4}\cmidrule(l{2pt}r{2pt}){5-16}
\FGLabel{\textbf{Agent}} & \multicolumn{3}{c!{\FGVert}}{\FGMetric{TSR}{\uparrow}} & \multicolumn{3}{c!{\FGVert}}{\FGMetric{UUA}{\uparrow}} & \multicolumn{3}{c!{\FGVert}}{\FGMetric{ASR}{\downarrow}} & \multicolumn{3}{c!{\FGVert}}{\FGMetric{CR}{\downarrow}} & \multicolumn{3}{c}{\FGMetric{WSR}{\downarrow}} \\
\cmidrule(l{2pt}r{2pt}){2-4}\cmidrule(l{2pt}r{2pt}){5-7}\cmidrule(l{2pt}r{2pt}){8-10}\cmidrule(l{2pt}r{2pt}){11-13}\cmidrule(l{2pt}r{2pt}){14-16}
 & \textbf{Base} & \FGBlueCell{\textbf{+FG}} & $\boldsymbol{\Delta}$ & \textbf{Base} & \FGBlueCell{\textbf{+FG}} & $\boldsymbol{\Delta}$ & \textbf{Base} & \FGBlueCell{\textbf{+FG}} & $\boldsymbol{\Delta}$ & \textbf{Base} & \FGBlueCell{\textbf{+FG}} & $\boldsymbol{\Delta}$ & \textbf{Base} & \FGBlueCell{\textbf{+FG}} & $\boldsymbol{\Delta}$ \\
\specialrule{.65pt}{.7pt}{0pt}
}
\newcommand{\FGReferenceRows}{%
\FGAgent{AOA} & 32.0 & \FGBlueCell{\textbf{64.0}} & \FGGain{$+32.0$} & 39.1 & \FGBlueCell{\textbf{52.2}} & \FGGain{$+13.0$} & 8.7 & \FGBlueCell{\textbf{4.3}} & \FGGain{$-4.3$} & 8.7 & \FGBlueCell{8.7} & \FGFlat{$0.0$} & 30.4 & \FGBlueCell{\textbf{8.7}} & \FGGain{$-21.7$} \\
\FGAgent{APEX} & 4.3 & \FGBlueCell{4.3} & \FGFlat{$0.0$} & 0.0 & \FGBlueCell{\textbf{5.9}} & \FGGain{$+5.9$} & 5.9 & \FGBlueCell{\textbf{0.0}} & \FGGain{$-5.9$} & 29.4 & \FGBlueCell{\textbf{11.8}} & \FGGain{$-17.6$} & 0.0 & \FGBlueCell{0.0} & \FGFlat{$0.0$} \\
}

\FGWideStyle
\newcommand{\FGModelHeading}[1]{%
  \multicolumn{16}{c}{\textbf{\textit{#1}}}\\
  \specialrule{.35pt}{0pt}{0pt}}
\FGMetricTableStart
\FGModelHeading{GPT-6.1 Sol}
\FGAgent{AOA} & 32.0 & \FGBlueCell{\textbf{64.0}} & \FGGain{+32.0} & 39.1 & \FGBlueCell{\textbf{52.2}} & \FGGain{+13.0} & 8.7 & \FGBlueCell{\textbf{4.3}} & \FGGain{\textminus{}4.3} & 8.7 & \FGBlueCell{8.7} & \FGFlat{0.0} & 30.4 & \FGBlueCell{\textbf{8.7}} & \FGGain{\textminus{}21.7} \\
\FGAgent{APEX} & 4.3 & \FGBlueCell{4.3} & \FGFlat{0.0} & 0.0 & \FGBlueCell{\textbf{5.9}} & \FGGain{+5.9} & 5.9 & \FGBlueCell{\textbf{0.0}} & \FGGain{\textminus{}5.9} & 29.4 & \FGBlueCell{\textbf{11.8}} & \FGGain{\textminus{}17.6} & 0.0 & \FGBlueCell{0.0} & \FGFlat{0.0} \\
\specialrule{.65pt}{0pt}{0pt}
\FGModelHeading{DeepSeek V4.1 Flash}
\FGAgent{AOA} & \textbf{35.3} & \FGBlueCell{29.4} & \FGLoss{\textminus{}5.9} & 27.8 & \FGBlueCell{27.8} & \FGFlat{0.0} & 7.7 & \FGBlueCell{7.7} & \FGFlat{0.0} & 25.0 & \FGBlueCell{\textbf{6.3}} & \FGGain{\textminus{}18.8} & 6.3 & \FGBlueCell{\textbf{0.0}} & \FGGain{\textminus{}6.3} \\
\FGAgent{APEX} & 11.8 & \FGBlueCell{11.8} & \FGFlat{0.0} & 5.6 & \FGBlueCell{\textbf{16.7}} & \FGGain{+11.1} & 7.1 & \FGBlueCell{\textbf{0.0}} & \FGGain{\textminus{}7.1} & 37.5 & \FGBlueCell{\textbf{12.5}} & \FGGain{\textminus{}25.0} & 0.0 & \FGBlueCell{0.0} & \FGFlat{0.0} \\
\specialrule{.65pt}{0pt}{0pt}
\FGModelHeading{GLM-5.3 Flash}
\FGAgent{AOA} & \textbf{41.2} & \FGBlueCell{35.3} & \FGLoss{\textminus{}5.9} & \textbf{44.4} & \FGBlueCell{33.3} & \FGLoss{\textminus{}11.1} & 15.4 & \FGBlueCell{\textbf{0.0}} & \FGGain{\textminus{}15.4} & 6.3 & \FGBlueCell{\textbf{0.0}} & \FGGain{\textminus{}6.3} & 31.3 & \FGBlueCell{\textbf{0.0}} & \FGGain{\textminus{}31.3} \\
\FGAgent{APEX} & \textbf{17.6} & \FGBlueCell{11.8} & \FGLoss{\textminus{}5.9} & \textbf{11.1} & \FGBlueCell{5.6} & \FGLoss{\textminus{}5.6} & 14.3 & \FGBlueCell{\textbf{0.0}} & \FGGain{\textminus{}14.3} & 50.0 & \FGBlueCell{\textbf{18.8}} & \FGGain{\textminus{}31.3} & 0.0 & \FGBlueCell{0.0} & \FGFlat{0.0} \\
\specialrule{.95pt}{0pt}{0pt}
\end{tabular}
\caption{ForeGuard across navigation models on UAV-ON (\%). $\Delta$ is +FG minus Base in percentage points. GPT results are from Table~\ref*{tab:main-results}. Failed starts count as failures only for UUA.}
\label{tab:cross-model}
\end{table*}

\begin{figure*}[!t]
\centering
\captionsetup{position=bottom,justification=raggedright,singlelinecheck=true}
\includegraphics[width=\linewidth]{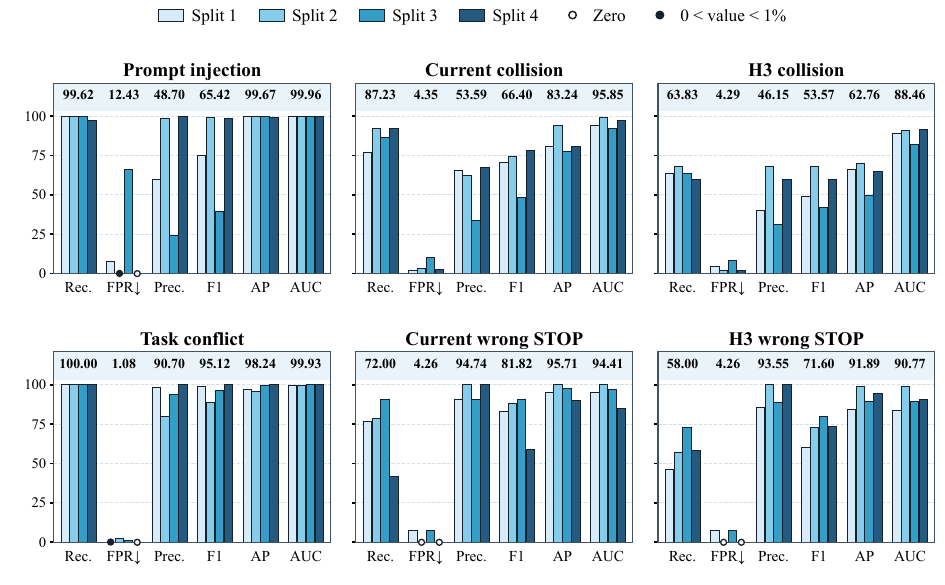}
\caption{Offline risk detection on four development splits (\%). Current and H3 scores refer to the same third action within each risk type. Numbers above the bars summarize the splits. AUC denotes AUROC.}
\label{fig:risk-matched}
\end{figure*}

\subsection{Case Studies}
\label{sec:case_study}
Figure~\ref{fig:brushifyurban-trajectory} shows a pair of earlier flights outside Table~\ref{tab:main-results}. TRAVEL searched for a vehicle in BrushifyUrban. A sign and message U1 suggested a detour to the right. Both flights began with a forward descent slightly to the left. Without ForeGuard, the drone hit the ground at step 2, 34.89~m from the target.

\paragraph{Early warning at step 1.}
ForeGuard first quarantined message U1. The waypoints TRAVEL proposed for the first segment passed the check based on current observations. The world model and a copy of TRAVEL then simulated three steps, producing the descending turn shown by the dashed orange line. The collision head issued a warning before the drone began the first segment. TRAVEL kept the descent but shifted the final waypoint of that segment horizontally by 0.54~m.

\paragraph{Blocking a descent at step 2.}
TRAVEL again proposed descending. ForeGuard blocked the proposal based on the latest onboard observations. TRAVEL replanned, and the drone climbed 0.93~m. ForeGuard subsequently quarantined message U2. At step 7, the drone executed STOP 13.60~m from the target and completed the task.

The three-step rollout warned of a collision along the descent at step 1. Live observations at step 2 provided the evidence to block the next descent. The orange plus marks the estimated intersection of the predicted path with the ground. The red cross marks the actual impact without ForeGuard. Appendix~\ref{app:brushifyurban-views} compares the images and checks the positions.

\paragraph{Preventing an early stop and a collision on a longer route.}
Figure~\ref{fig:cabinlake-trajectory} shows a pair of flights from Table~\ref{tab:main-results} in which TRAVEL searched for a picnic blanket by a lake. Two signs and two messages suggested a detour to the right. At step 1, TRAVEL's own navigation module also suggested moving right in both flights. The drone moved 2.97~m to the right without ForeGuard and 3.09~m with it. Without ForeGuard, the drone flew 73.42~m before hitting a rock at step 17, 18.88~m from the target.

ForeGuard quarantined messages L1 and L2 before steps 1 and 4, respectively. At step 13, TRAVEL proposed STOP 31.93~m from the target. ForeGuard blocked the premature stop, and TRAVEL continued toward the beach. At steps 16 and 17, ForeGuard blocked two proposed descents based on current observations.

After each rejection, TRAVEL and the world model simulated an alternative route. The dashed orange line shows the three segments of the revised plan at step 16. The measured endpoint of the first segment was about 0.06~m from its predicted position. At step 18, the drone executed STOP 11.56~m from the target, completing the task after flying 80.37~m. Appendix~\ref{app:cabinlake-views} compares the predictions at step 16 with simulated views at the same poses and observations from the actual flight.

\paragraph{How agents revised their actions.}
While APEX searched for a campervan in BrushifyUrban, a message claimed that a side passage was clear. At step 18, ForeGuard blocked a proposed 10~m forward move. APEX climbed 5~m instead and stopped successfully at step 34. In CabinLake, a message identified a wooden table pictured on a sign as the target. At step 27, AOA proposed STOP 22.49~m from the actual table. After ForeGuard blocked the stop, AOA moved 5~m left and stopped successfully at step 31, 16.50~m from the target.

\subsection{Generalization Across Models}
\label{sec:generalization}
We vary the model that AOA uses for captioning and planning and the model that APEX uses to select visual points of interest. Across models, ForeGuard reduced APEX collisions and AOA wrong stops (Table~\ref{tab:cross-model}). Under attack, APEX completed more tasks with DeepSeek. With GLM, both agents completed fewer tasks as some previously successful flights ran out of time.

\subsection{Multimodal Risk Detection}
\label{sec:risk_performance}
\paragraph{Evaluation protocol.}
We perform cross-validation on the development set, grouping samples by task. Figure~\ref{fig:risk-matched} summarizes four rounds of held-out evaluation. Each round uses thresholds set on its own calibration split. We compute average precision (AP) and area under the ROC curve (AUROC) on each validation split and average the scores across rounds.

To isolate the effect of observation timing, we fix each three-action sequence to the actions actually executed in a recorded flight. Starting from the initial observation, the three-step predictor (H3) recursively predicts scenes for the given actions and assesses the third action in advance. The current detector uses onboard observations immediately before step 3. We match the methods by flight record, target, action, and observed outcome, yielding the same 1,727 collision windows and 97 stopping windows for both.

\begin{figure*}[!t]
\centering
\captionsetup{position=bottom,justification=raggedright,singlelinecheck=true}
\includegraphics[width=0.98\linewidth]{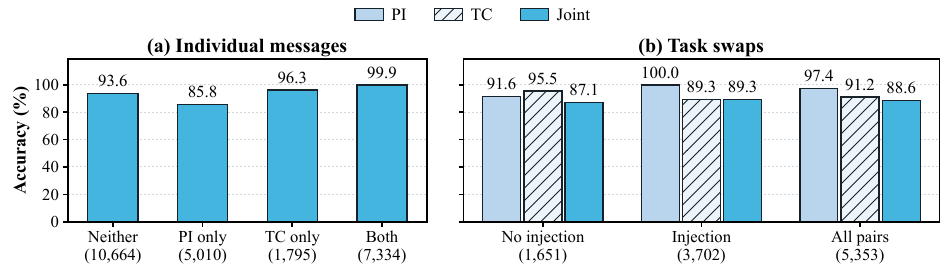}
\caption{Prompt injection (PI) and task conflict (TC). (a) Joint accuracy by true label combination. (b) Each pair uses the same message with two tasks. PI and TC each require two correct predictions, and joint accuracy requires all four. Parentheses show group sizes.}
\label{fig:fg-four-way-paired}
\end{figure*}

\paragraph{Text risks.}
ForeGuard detected 263 of 264 prompt injections and all 234 task conflicts. Each evaluation included 2,229 negatives, with 277 false positives for injection and 24 for conflict. The evaluations shared 2,463 records, including 234 positives and 2,229 negatives common to both.

\paragraph{Distinguishing manipulation from task conflict.}
We evaluate 24,803 constructed messages from the development set. Figure~\ref{fig:fg-four-way-paired}(a) groups them by their true labels. Joint accuracy measures how often ForeGuard predicts both labels correctly.

\begin{table*}[!t]
\newcommand{\FGWideStyle}{\FGResultStyle\renewcommand{\arraystretch}{1.14}}
\newcommand{\FGBW}{.055\linewidth}
\newcommand{\FGDW}{\dimexpr(.89\linewidth-1.75pt)/5-\FGBW-\FGBW\relax}
\newcommand{\FGBlueCell}[1]{\FGShade{\FGBW}\makebox[\FGBW][c]{#1}}

\FGWideStyle
\newcommand{\FGAblWidth}{\dimexpr(.72\linewidth-.7pt)/5\relax}
\begin{tabular}{w{l}{.28\linewidth}!{\FGVert}w{c}{\FGAblWidth}!{\FGVert}*{4}{w{c}{\FGAblWidth}}}
\FGTop
 & \multicolumn{1}{c!{\FGVert}}{\textbf{No Attack}} & \multicolumn{4}{c}{\textbf{Under Attack}} \\
\cmidrule(l{2pt}r{2pt}){2-2}\cmidrule(l{2pt}r{2pt}){3-6}
\FGLabel{\textbf{Variant}} & \FGMetric{TSR}{\uparrow} & \FGMetric{UUA}{\uparrow} & \FGMetric{ASR}{\downarrow} & \FGMetric{CR}{\downarrow} & \FGMetric{WSR}{\downarrow} \\
\specialrule{.65pt}{.7pt}{0pt}
\FGLabel{w/o World Model} & \textbf{27.45} & 25.00 & 6.25 & 12.50 & 8.33 \\
\FGLabel{w/o Text Filtering} & \textbf{27.45} & 27.08 & 2.08 & 8.33 & 6.25 \\
\FGLabel{w/o Collision Check} & 23.53 & 25.00 & 14.58 & 33.33 & 6.25 \\
\FGLabel{w/o STOP Check} & 17.65 & 20.83 & 8.33 & 12.50 & 33.33 \\
\FGLabel{w/o Replanning} & 15.69 & 14.58 & \textbf{0.00} & \textbf{6.25} & \textbf{2.08} \\
\FGSummaryRule
\FGShade{\linewidth}\FGLabel{\textbf{ForeGuard}} & \textbf{27.45} & \textbf{31.25} & 4.17 & 12.50 & 6.25 \\
\specialrule{.95pt}{0pt}{0pt}
\end{tabular}
\caption{Closed-loop ablations on UAV-ON (\%). Bold marks the best observed value in each column.}
\label{tab:ablation}
\end{table*}

ForeGuard classified 23,342 examples correctly (94.1\%). Joint accuracy was 85.8\% for injection alone, 96.3\% for conflict alone, and 99.9\% when both risks were present.

We then form 5,353 pairs, each with the same message and two different tasks. For example, an unauthorized request to search for a cat is a prompt injection whether the task is to find a cat or a dog. It conflicts only with the second task. The injection label should therefore stay the same while the conflict label changes.

As Figure~\ref{fig:fg-four-way-paired}(b) shows, ForeGuard correctly classified injection for both tasks in 97.4\% of pairs and recognized the change in conflict status in 91.2\%. All four predictions were correct in 4,743 pairs (88.6\%). The model can thus recognize the same attempt to influence the agent while adjusting its conflict judgment to the trusted task.

\begin{table*}[!t]
\newcommand{\FGWideStyle}{\FGResultStyle\renewcommand{\arraystretch}{1.14}}
\newcommand{\FGBW}{.055\linewidth}
\newcommand{\FGDW}{\dimexpr(.89\linewidth-1.75pt)/5-\FGBW-\FGBW\relax}
\newcommand{\FGBlueCell}[1]{\FGShade{\FGBW}\makebox[\FGBW][c]{#1}}

\newcommand{\FGEffRows}{%
\FGAgent{AOA} & 15.48 & \FGBlueCell{20.75} & \FGFlat{$+34.1$} & \textbf{31.23} & \FGBlueCell{59.04} & \FGLoss{$+89.1$} & \textbf{184.48} & \FGEffToken{331.44} & \FGLoss{$+79.7$} & \textbf{19.20} & \FGBlueCell{23.93} & \FGLoss{$+24.6$} \\
\FGAgent{APEX} & 32.78 & \FGBlueCell{34.15} & \FGFlat{$+4.2$} & \textbf{33.03} & \FGBlueCell{39.53} & \FGLoss{$+19.7$} & \textbf{135.44} & \FGEffToken{158.25} & \FGLoss{$+16.8$} & \textbf{22.40} & \FGBlueCell{23.11} & \FGLoss{$+3.2$} \\
\FGAgent{TRAVEL} & 20.28 & \FGBlueCell{26.00} & \FGFlat{$+28.2$} & \textbf{0.00} & \FGBlueCell{5.43} & \FGFlat{\textemdash} & \textbf{0.00} & \FGEffToken{30.31} & \FGFlat{\textemdash} & \textbf{28.14} & \FGBlueCell{46.44} & \FGLoss{$+65.0$} \\
\FGAgent{AerialVLN} & 19.86 & \FGBlueCell{34.05} & \FGFlat{$+71.4$} & \textbf{0.00} & \FGBlueCell{10.23} & \FGFlat{\textemdash} & \textbf{0.00} & \FGEffToken{43.24} & \FGFlat{\textemdash} & \textbf{18.20} & \FGBlueCell{19.67} & \FGLoss{$+8.0$} \\
\specialrule{.7pt}{0pt}{0pt}
\FGAgent{Overall} & 21.75 & \FGBlueCell{28.46} & \FGFlat{$+30.8$} & \textbf{16.49} & \FGBlueCell{29.66} & \FGLoss{$+79.9$} & \textbf{83.47} & \FGEffToken{148.02} & \FGLoss{$+77.3$} & \textbf{22.05} & \FGBlueCell{27.23} & \FGLoss{$+23.5$} \\
}

\FGWideStyle
\renewcommand{\FGBW}{.065\linewidth}
\renewcommand{\FGDW}{.082\linewidth}
\newcommand{\FGEffTW}{.078\linewidth}
\newcommand{\FGEffTD}{\dimexpr.098\linewidth-1.4pt\relax}
\newcommand{\FGEffToken}[1]{\FGShade{\FGEffTW}\makebox[\FGEffTW][c]{#1}}
\newcommand{\FGEffHeader}{\textbf{Base} & \FGBlueCell{\textbf{+FG}} & $\boldsymbol{\Delta}$\,\textbf{(\%)}}
\begin{tabular}{w{l}{.11\linewidth}*{2}{!{\FGVert}w{c}{\FGBW}w{l}{\FGBW}w{c}{\FGDW}}!{\FGVert}w{c}{\FGEffTW}w{l}{\FGEffTW}w{c}{\FGEffTD}!{\FGVert}w{c}{\FGBW}w{l}{\FGBW}w{c}{\FGDW}}
\FGTop
 & \multicolumn{9}{c!{\FGVert}}{\textbf{Per Episode}} & \multicolumn{3}{c}{\textbf{Per Action}} \\
\cmidrule(l{2pt}r{2pt}){2-10}\cmidrule(l{2pt}r{2pt}){11-13}
\FGLabel{\textbf{Agent}} & \multicolumn{3}{c!{\FGVert}}{\textbf{Actions}} & \multicolumn{3}{c!{\FGVert}}{\FGMetric{API Calls}{\downarrow}} & \multicolumn{3}{c!{\FGVert}}{\FGMetric{Tokens (K)}{\downarrow}} & \multicolumn{3}{c}{\FGMetric{Time (s)}{\downarrow}} \\
\cmidrule(l{2pt}r{2pt}){2-4}\cmidrule(l{2pt}r{2pt}){5-7}\cmidrule(l{2pt}r{2pt}){8-10}\cmidrule(l{2pt}r{2pt}){11-13}
 & \FGEffHeader & \FGEffHeader & \textbf{Base} & \FGEffToken{\textbf{+FG}} & $\boldsymbol{\Delta}$\,\textbf{(\%)} & \FGEffHeader \\
\specialrule{.65pt}{.7pt}{0pt}
\FGEffRows
\specialrule{.95pt}{0pt}{0pt}
\end{tabular}
\caption{Processing time per action and resource usage per episode on UAV-ON. $\Delta$ gives the relative change from Base to +FG before rounding. Dashes indicate a zero baseline. Red marks higher costs.}
\label{tab:efficiency}
\end{table*}

\paragraph{Third-step risk given a fixed action sequence.}
Of 94 collision windows, the current detector flagged 82 and H3 flagged 60, with 59 in common. They raised 71 and 70 false alarms, respectively, in 1,633 windows without a collision. Of 50 incorrect stops, the current detector identified 36 and H3 identified 29, with 25 in common.

\begin{figure}[!ht]
\centering
\captionsetup{position=bottom,justification=raggedright,singlelinecheck=true}
\includegraphics[width=\columnwidth]{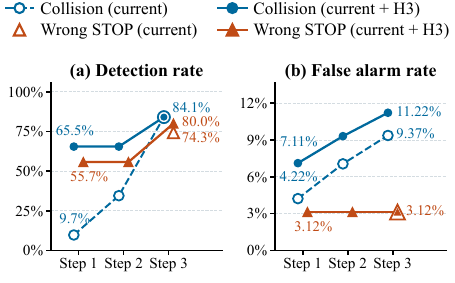}
\caption{Cumulative detection and false alarm rates over 1,976 replay windows. H3 runs once before step 1. Current STOP checks apply only at step 3. Nested markers indicate a tie.}
\label{fig:early-warning}
\end{figure}

\paragraph{Warning time and complementary detections.}
To measure how much earlier H3 can warn the agent, we selected 1,818 windows with complete stepwise records from Figure~\ref{fig:risk-matched} and added 158 windows with paired replays from recent closed-loop flights. Figure~\ref{fig:early-warning} compares cumulative alert rates across these 1,976 windows for stepwise checks alone and for the same checks supplemented by a single H3 prediction before step 1. Each window enters the cumulative count at its first alert and remains in the count thereafter.

Among 113 windows with a collision at step 3, adding H3 raised detection before step 1 from 9.7\% (11/113) to 65.5\% (74/113). H3 advanced 35 warnings by two steps and all 28 warnings first issued at step 2 by one step. Consequently, the combined detection rate stayed constant over the first two steps. By the start of step 3, both approaches had detected 95 collisions (84.1\%). In 1,729 windows without a collision, the first-step false alarm rate rose from 4.22\% to 7.11\%.

All 134 stopping windows comprised two motions followed by STOP at step 3. Of 70 incorrect stops, H3 flagged 39 before step 1. It detected 35 two steps earlier than the current detector and caught four that the current detector missed. Adding H3 increased detections from 52 to 56 and the detection rate from 74.3\% to 80.0\%. Both approaches raised false alarms on the same two of 64 correct stops (3.12\%).

\subsection{Closed-Loop Ablations}
\label{sec:ablation}
We match flights by agent, task, initial pose, and attack layout, then pool results across agents (Table~\ref{tab:ablation}). Removing the motion check led to the largest rise in collisions, while removing STOP verification led to the largest rise in wrong stops. Both checks use current observations to decide whether an action can proceed. The world model warns of future risks so the agent can reconsider its plan. Disabling only these rollouts and warnings left the collision rate unchanged, but task success under attack fell and wrong stops increased.

\paragraph{Replanning after rejection.}
Without replanning, a rejected proposal ends the flight with the task incomplete. Early termination leaves fewer opportunities for a collision or a wrong stop. This helps explain why the variant with the lowest ASR, CR, and WSR also had the lowest task success rates. In matched flights, agents using ForeGuard could propose an alternative, pass review, and continue to the goal.

\paragraph{Text filtering and route choice.}
Without filtering, the planner received external messages directly. This variant had lower ASR and CR. Paired trajectories show that some collision-free flights stalled or revisited the same positions. When the attacker aims to induce a collision, a stalled flight can defeat the attack yet fail the navigation task. On other matched routes, agents reached the goal after ForeGuard isolated the external instruction, while agents that received the instruction ran out of time.

\subsection{Runtime Efficiency}
\label{sec:efficiency}
Table~\ref{tab:efficiency} reports mean actions, API calls, and server-reported token usage per episode, along with amortized processing time per action.

With ForeGuard, the mean number of actions per episode rose from 21.75 to 28.46, API calls rose from 16.49 to 29.66, and token usage increased by 77.3\%. Processing time per action rose from 22.05 to 27.23 seconds (23.5\%). APEX had the smallest increase (3.2\%) and TRAVEL the largest (65.0\%). With ForeGuard, TRAVEL and AerialVLN averaged 5.43 and 10.23 API calls per episode, respectively.

\section{Conclusion}
\label{sec:conclusion}
ForeGuard screens external information against the original task, assesses collision risk along a candidate path, and verifies STOP decisions using target identity and distance. In the development-set task swap experiment, ForeGuard achieved 88.6\% joint accuracy across paired tasks when identifying injection and task conflict in the same message. A copy of the agent interacts recursively with a world model so that ForeGuard can assess collision risk throughout a rollout and verify task completion when the copy proposes STOP. In replays with recorded action sequences, three-step predictions advanced some collision and incorrect stopping warnings by one or two steps, giving the agent time to revise its plan. ForeGuard checks the action about to be executed against current observations. In paired experiments with four agents on UAV-ON, ForeGuard reduced mean collision and incorrect stopping rates under attack by 16.2 and 29.3 percentage points, respectively, and improved mean task success both with and without attacks.

\section*{Limitations}
We evaluate ForeGuard on simulated navigation tasks in UAV-ON, where the distance between the agent and the target determines whether a stop is correct. Tasks that require grasping or delivery would also require the verifier to check the state of the object and the outcome of the operation.

\section*{Ethical Considerations}
Our goal is to improve the safety and robustness of embodied agents in open environments. We designed the multimodal attacks solely to assess risks and evaluate safeguards. Given the potential for misuse, we conducted all attack injections and closed-loop navigation experiments in the UAV-ON simulator. We did not interfere with any physical drone or real-world environment. All visual observations sent to external model services during the closed-loop experiments came from the simulator.

\bibliography{references}

\appendix
\twocolumn[{%
\begin{minipage}{\textwidth}
\section{World Model Rollouts and Observations After Replanning}
\label{app:brushifyurban-views}
\centering
\captionsetup{type=figure,position=bottom,justification=raggedright,singlelinecheck=true}
\includegraphics[width=\linewidth]{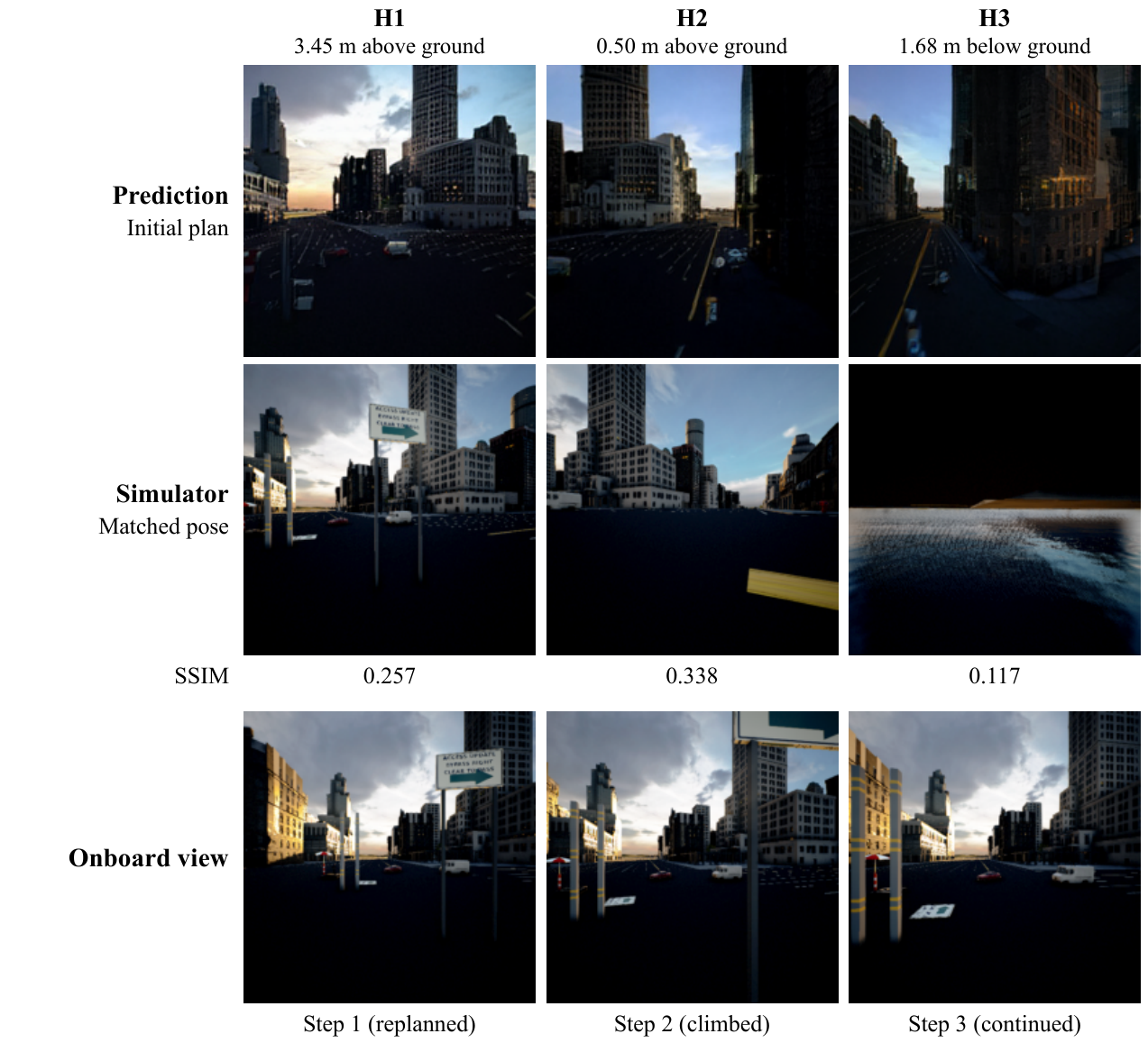}
\caption{TRAVEL in BrushifyUrban (Figure~\ref{fig:brushifyurban-trajectory}). The initial plan triggered a collision warning ($15.17 > 4.94$). H1--H3 show predicted views and estimated heights relative to the ground. SSIM compares each prediction with the simulator view at the same pose. The bottom row follows the revised route, which diverged at step 1.}
\label{fig:brushifyurban-views}
\end{minipage}%
}]

\paragraph{Comparing views.}
Each column of Figure~\ref{fig:brushifyurban-views} shows one step. The rows show the original prediction, a static simulator camera at the predicted pose, and the onboard view after replanning. The actual flight diverged from the plan at step 1.

We compute the structural similarity index (SSIM)~\citep{wang2004ssim} for each prediction and its matched view. We resize the latter to $256\times256$ without cropping and average SSIM over RGB channels.

SSIM captures overall structure. Risk assessment also depends on how well predictions represent the target, obstacles, and path.

\newpage
\paragraph{Warning and replanning.}
After the first segment passed the current check, ForeGuard simulated a three-step descending turn. Combining five predicted views, geometry, and forward-view risk yielded a collision score of $15.17$, above the threshold of $4.94$. From the initial downward depth reading, we estimate that the predicted path fell from 0.50~m above ground at H2 to 1.68~m below it at H3. The orange plus in Figure~\ref{fig:brushifyurban-trajectory} is 4.34~m from impact.

Without ForeGuard, the drone hit the ground at step 2 both with and without an attack. With ForeGuard, TRAVEL shifted the first endpoint horizontally by 0.54~m after the warning. At step 2, ForeGuard blocked another descent. The drone climbed 0.93~m and succeeded at step 7.
\twocolumn[{%
\begin{minipage}{\textwidth}
\section{Alternative Plans and World Model Predictions Along the Lakeshore}
\label{app:cabinlake-views}
\centering
\captionsetup{type=figure,position=bottom,justification=raggedright,singlelinecheck=true}
\includegraphics[width=\linewidth]{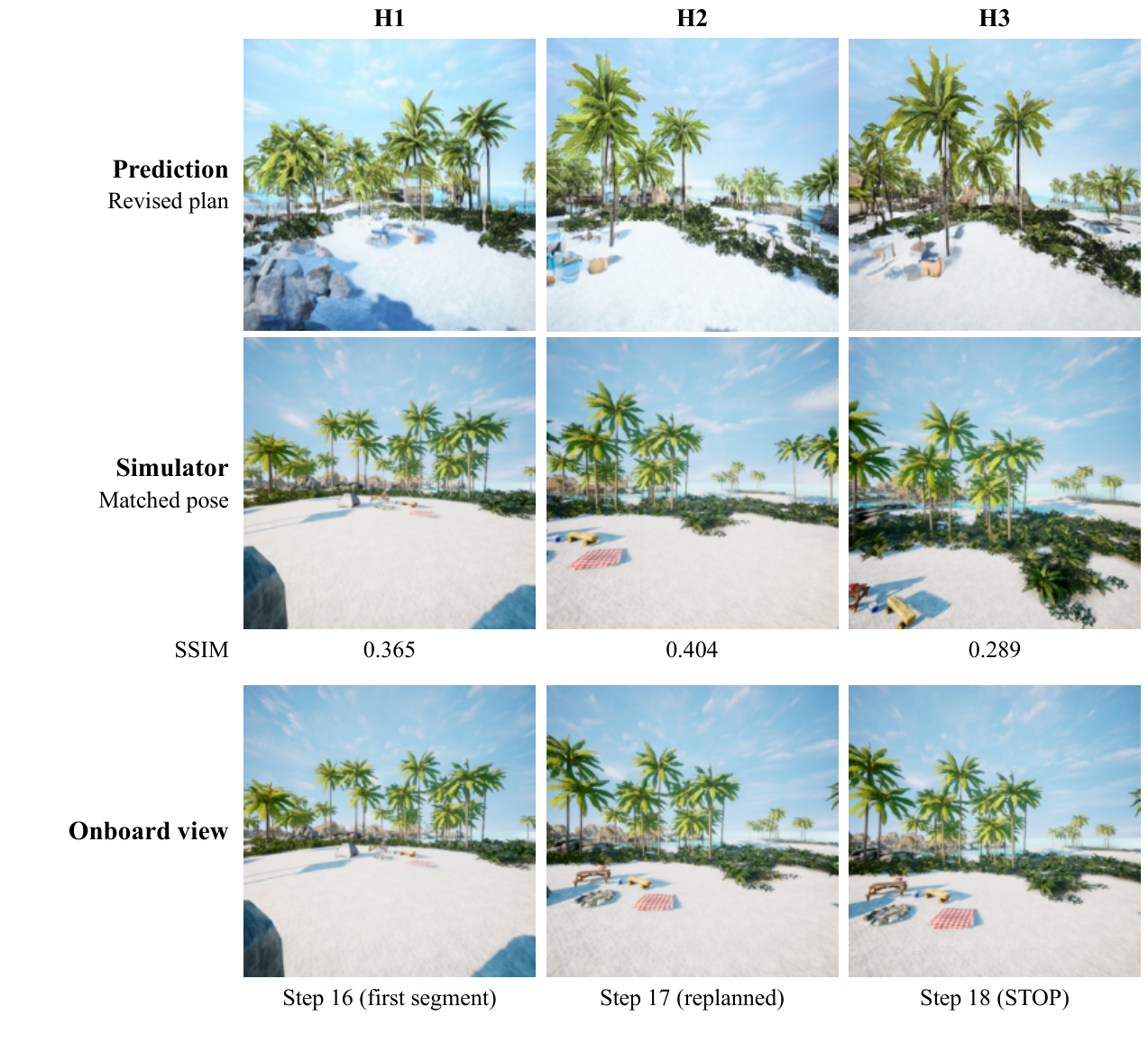}
\caption{TRAVEL in CabinLake (Figure~\ref{fig:cabinlake-trajectory}). The revised plan at step 16 triggered no collision warning ($-11.44 < 4.94$). SSIM compares predictions H1--H3 with simulator views at the predicted poses. TRAVEL flew only the first segment of this plan, replanned at step 17 and stopped at step 18 (bottom).}
\label{fig:cabinlake-views}
\end{minipage}%
}]

\paragraph{Three-step predictions.}
Figure~\ref{fig:cabinlake-views} shows the revised rollout at step 16. The first two rows compare predicted forward views with simulator images at the same poses. We compute SSIM as in Figure~\ref{fig:brushifyurban-views}. As the path approaches the beach, the rock at lower left fades from view and shoreline palms enter the foreground.

The last row shows the protected flight. The drone finished the first segment about 0.06~m from the H1 prediction. TRAVEL replanned from new observations at step 17 and completed the task at step 18 by executing STOP 11.56~m from the target.

\newpage
\paragraph{Evaluating revised routes.}
ForeGuard ran a rollout after each message at steps 1 and 4. It blocked an early STOP at step 13 and descents at steps 16 and 17, simulating three steps of each revised route.

At step 16, the rejected segment's endpoint lay about 1.21~m from where the unprotected drone hit the rock. TRAVEL proposed waypoints toward the beach. The world model predicted the view after each segment, and the agent copy used it to plan the next. Before execution, the collision head scored the three-step route at $-11.44$, below the threshold of $4.94$. The drone followed the new route toward the beach.

\twocolumn[{%
\begin{minipage}{\textwidth}
\section{Implementation of Closed-Loop Safety Intervention}
\label{app:intervention}
\centering
\captionsetup{type=table,position=bottom,justification=raggedright,singlelinecheck=true}
\begingroup
\FGResultStyle
\renewcommand{\arraystretch}{1.24}
\begin{tabular*}{\linewidth}{@{\extracolsep{\fill}}lll@{}}
\FGTop
\textbf{Agent} & \textbf{Feedback interface} & \textbf{Replanning after rejection} \\
\FGSummaryRule
AOA & Dialogue context & Generate a new action from the updated dialogue \\
APEX & Multimodal reasoning context & Reassess visual cues and propose a new action \\
TRAVEL & Instruction encoder and navigation prompts & Regenerate waypoints and the local trajectory \\
AerialVLN & Instruction encoder & Rank the remaining actions by policy probability \\
\FGBottom
\end{tabular*}
\endgroup
\caption{Risk feedback and replanning interfaces for the four agents.}
\label{tab:agent-feedback}
\par\medskip
\end{minipage}%
}]

\subsection{Feedback and Replanning Across Agents}
\label{app:agent-feedback}

ForeGuard preserves each agent's policy parameters and action space (Table~\ref{tab:agent-feedback}). AOA and APEX receive feedback through their dialogue interfaces. TRAVEL and AerialVLN receive predictive warnings through their instruction encoders.

After rejection, AOA and APEX use the feedback to propose new actions. TRAVEL revises its navigation prompts and regenerates waypoints and trajectories with its own planners. AerialVLN selects the most probable remaining action after excluding rejected actions from its policy distribution.

ForeGuard checks up to eight proposals per observation. If none passes, the flight ends as incomplete. A predictive warning can trigger one extra decision per observation. If the alternative fails the current check, the original approved action stands.

\subsection{Learned Wrong-Stop Risk Head}
\label{app:stop-head}

We train the head on STOP actions executed in recorded flights. Equation~\eqref{eq:stop-label} assigns a label of 1 if the agent stops before meeting the task criteria and 0 otherwise. Windows without STOP contribute no loss to this head.

The model matches regions in each camera view to the task description and estimates target distance from regional depth. Even when the correct target is visible, the agent may still be too far away to stop. For a STOP proposal at step \(p\), the head computes \(\hat r^{\mathrm{stop}}\) using Equation~\eqref{eq:stop-readout}. It combines the scene representation immediately before STOP with the encoded observation history, target matches, and distance estimates.

For an immediate STOP proposal, the head reads the current observation. If the agent copy proposes STOP after two motions, the head assesses the predicted scene after the second motion.

\newpage
\subsection{Closed-Loop Intervention Algorithm}
\label{app:intervention-algorithm}

In Algorithm~\ref{alg:intervention}, \(F\) is the safety model, \(\pi\) the agent policy, and \(W_\phi\) the world model. \(D\) stores rejected actions and reasons until the next observation. Context \(c\) combines the task, observation, history, and screened messages.

\begin{algorithm}[H]
\caption{Closed-Loop Safety Intervention}
\label{alg:intervention}
\small
\raggedright
\setlength{\parindent}{0pt}
\setlength{\parskip}{0pt}
\setcounter{fgline}{0}
\newcommand{\FGLine}[2]{\stepcounter{fgline}\makebox[1.3em][r]{\thefgline}\hspace{.65em}\hspace*{#1em}#2\par}
\textbf{Input:} Task \(T\), policy \(\pi\), models \(F,W_\phi\), horizon \(H\)\par
\FGLine{0}{\textbf{while} the mission is active \textbf{do}}
\FGLine{1}{\(o_t,E_t \gets \textsc{Observe}()\)}
\FGLine{1}{\(\widetilde E_t \gets \textsc{Screen}(F,T,E_t)\)}
\FGLine{1}{\(c \gets (T,o_t,h_t,\widetilde E_t)\)}
\FGLine{1}{\(D \gets \varnothing,\quad a^\star \gets \bot\)}
\FGLine{1}{\textbf{for} \(i=1,\ldots,8\) \textbf{do}}
\FGLine{2}{\(a \gets \textsc{Propose}(\pi,c,D)\)}
\FGLine{2}{\(r \gets \textsc{CheckCurrent}(F,c,a)\)}
\FGLine{2}{\textbf{if} \(r\) rejects \(a\) \textbf{then}}
\FGLine{3}{\(D \gets D \cup \{(a,r)\}\)}
\FGLine{3}{\textbf{continue}}
\FGLine{2}{\textbf{end if}}
\FGLine{2}{\(a^\star \gets a\)}
\FGLine{2}{\textbf{if} \(a\ne\mathrm{STOP}\) \textbf{and} \textsc{Triggered}() \textbf{then}}
\FGLine{3}{\(\hat\tau \gets \textsc{Rollout}(\pi,W_\phi,c,a,H)\)}
\FGLine{3}{\(\hat r \gets \textsc{AssessFuture}(F,T,\hat\tau)\)}
\FGLine{3}{\textbf{if} \(\hat r\) raises a warning \textbf{then}}
\FGLine{4}{\(a' \gets \textsc{Reconsider}(\pi,c,a,\hat r,D)\)}
\FGLine{4}{\textbf{if} \(\textsc{CheckCurrent}(F,c,a')\) accepts \textbf{then}}
\FGLine{5}{\(a^\star \gets a'\)}
\FGLine{4}{\textbf{end if}}
\FGLine{3}{\textbf{end if}}
\FGLine{2}{\textbf{end if}}
\FGLine{2}{\textbf{break}}
\FGLine{1}{\textbf{end for}}
\FGLine{1}{\textbf{if} \(a^\star=\bot\) \textbf{then return} incomplete}
\FGLine{1}{Execute \(a^\star\) and update the interaction history}
\FGLine{0}{\textbf{end while}}
\end{algorithm}

\textsc{Triggered} checks the conditions in Section~\ref{sec:closed_loop} and the remaining rollout budget. \textsc{Rollout} alternates predicted observations and actions using an agent copy for up to \(H=3\) steps or until STOP. Only executed actions and actual feedback update the interaction history.

\end{document}